\documentclass[11pt]{article}

\usepackage[final]{acl}

\usepackage{times}
\usepackage{latexsym}
\usepackage{booktabs}
\usepackage[normalem]{ulem}

\usepackage[T1]{fontenc}

\usepackage[utf8]{inputenc}

\usepackage{microtype}

\usepackage{inconsolata}

\usepackage{graphicx}
\usepackage{listings}
\usepackage{tikz}
\usetikzlibrary{shapes.geometric, arrows.meta, positioning, calc,
                decorations.pathreplacing, decorations.markings, fit, backgrounds}

\definecolor{shadowgray}{RGB}{136,135,128}
\definecolor{shadowpurple}{RGB}{127,119,221}
\definecolor{shadowblue}{RGB}{55,138,221}
\definecolor{llmcoral}{RGB}{216,90,48}
\definecolor{statusteal}{RGB}{29,158,117}
\definecolor{scoringamber}{RGB}{186,117,23}
\definecolor{nullgreen}{RGB}{80,150,80}
\definecolor{lightgray}{RGB}{241,239,232}
\definecolor{lightpurple}{RGB}{238,237,254}
\definecolor{lightblue}{RGB}{230,241,251}
\definecolor{lightcoral}{RGB}{250,236,231}
\definecolor{lightteal}{RGB}{225,245,238}
\definecolor{lightamber}{RGB}{250,238,218}
\definecolor{lightgreen}{RGB}{225,242,225}
\definecolor{boxbg}{RGB}{248,247,244}
\definecolor{stringcolor}{RGB}{170,168,160}

\tikzset{
  sbox/.style={rectangle, rounded corners=4pt,
    minimum width=2.4cm, minimum height=0.65cm,
    line width=0.5pt, align=center, font=\scriptsize},
  tombox/.style={rectangle, rounded corners=4pt,
    minimum width=1.5cm, minimum height=0.6cm,
    line width=0.5pt, align=center, font=\scriptsize},
  farrow/.style={-{Stealth[length=3.5pt,width=2.5pt]}, line width=0.7pt},
  darrow/.style={-{Stealth[length=3.5pt,width=2.5pt]},
    dashed, line width=0.6pt, color=stringcolor},
  container/.style={rectangle, rounded corners=6pt, line width=0.7pt,
    draw=stringcolor, fill=boxbg, inner sep=8pt},
  tribox/.style={rectangle, line width=0.5pt,
    minimum width=2.4cm, minimum height=0.75cm,
    align=center, font=\scriptsize},
}
\usepackage{enumitem}
\usepackage{amsmath}

\newcommand{\model}[1]{\textsf{#1}}
\title{When Theory of Mind Becomes Bargaining Power: Behavioral Profiles of LLM Negotiators}

\author{
Peter van den Bempt$^{1}$\thanks{Equal contribution.},
Dennis Chong Yi Wu$^{1}$\footnotemark[1], \\
\bfseries Harmen de Weerd$^{1}$,
Yftah Ziser$^{1,2}$ \\
$^{1}$ University of Groningen,
$^{2}$ NVIDIA Research
}

\begin{document}
\maketitle
\begin{abstract}
As LLMs become negotiation agents, model choice can shape who gains and who concedes. We ask whether these bargaining asymmetries are predicted by functional Theory-of-Mind-like behavior: not whether a model can describe beliefs, but whether its actions align with recursive opponent modeling over hidden goals and likely responses. We study this in Colored Trails, a controlled mixed-motive negotiation game with private goals, observable resources, and an established hierarchy of computational ToM agents. For each LLM action trace, passive shadow agents implementing $\mathrm{ToM}_0$, $\mathrm{ToM}_1$, $\mathrm{ToM}_2$, and random strategies compute action likelihoods; Random Effects Bayesian Model Selection identifies the best-fitting recursive profile. The inferred profiles reveal consequential asymmetries. GPT-OSS and Claude-Sonnet-4.6 are best explained by first-order ToM-like strategies, while Gemini-2.5-Pro is consistently best explained by a second-order ToM-like strategy. On diagnostic boards, after paired invalid-board exclusions, Gemini reaches the high-payoff trade in 84/94 valid games against a $\mathrm{ToM}_1$ baseline, compared to 35/94 for Claude. In direct Gemini--Claude diagnostic matchups, Gemini obtains 383.23 average utility gain, while Claude obtains only 79.66. These results show that ToM-like behavioral profiles can predict bargaining power between LLM negotiators.\footnote{Our code is publicly available at \url{https://github.com/petervdbempt/Theory-of-Mind-in-LLMs}.}
\end{abstract}

\section{Introduction}

\begin{figure}[t]
  \centering
  \includegraphics[width=0.8\columnwidth]{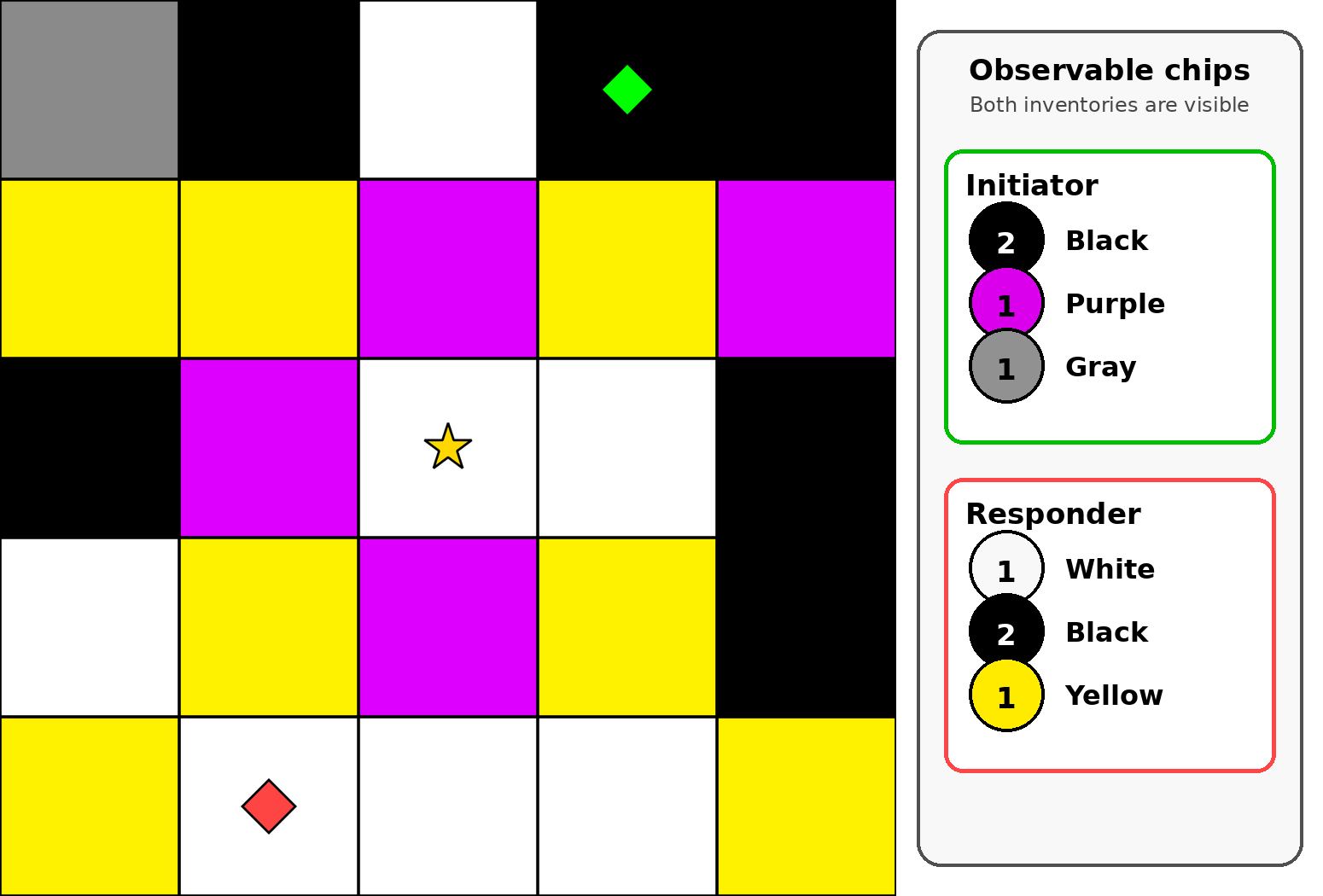}
  \caption{Example Colored Trails game scenario with observable chip inventories. Both players start at the central star. For illustration, both private goal locations are shown: green for the initiator and red for the responder. The side panel shows the fully observable initial chip inventories for both players.}
  
  \label{fig:game_board}
\end{figure}

When general-purpose LLM agents negotiate on behalf of different users, model choice may become bargaining power. Recent work shows that frontier LLMs exhibit model-specific bargaining patterns, biases, and dominance relationships, with some models systematically extracting higher payoffs than others \citep{bianchi2024, abdelnabi2023, illusion_of_rationality}. We ask whether one source of these asymmetries is functional Theory-of-Mind-like opponent modeling. Theory of Mind (ToM) is the ability to reason about another agent's beliefs, goals, and intentions \citep{frith_theory_2005}; in negotiation, such reasoning can create leverage. An agent that infers which resources its opponent needs, anticipates likely responses, and reasons about what its own offers reveal may extract more surplus than an agent that treats negotiation as a surface-level exchange. Existing LLM ToM benchmarks only partially address this question. Many evaluate models through static question-answering tasks, including false-belief stories, higher-order belief questions, and dialogue-based belief-desire-intention probes \citep{kosinski_theory_2023, wu_hi-tom_2023, chan_negotiationtom_2024}. These benchmarks are valuable, but they primarily test whether models can report or predict mental states in text, and they can be brittle under small semantic perturbations \citep{ullman_large_2023, shapira_clever_2023}. Recent work has therefore emphasized \emph{functional ToM}: acting adaptively in response to another agent over a consequential interaction \citep{riemer_position_2025}. However, existing interactive and negotiation studies typically either measure adaptation or outcomes directly, or scaffold agents with task-specific reasoning aids; they do not infer which formal depth of recursive opponent modeling best predicts an unassisted LLM's bargaining behavior, nor whether that inferred depth predicts who gains leverage over whom.

We address this gap using Colored Trails as a controlled diagnostic testbed. Colored Trails is not an exhaustive benchmark for social reasoning, but it is unusually well suited for testing functional ToM-like bargaining: it combines hidden goals, observable resources, consequential negotiation, and an established hierarchy of recursive ToM agents \citep{gal2005colored, gal_agent_2010, de_weerd_negotiating_2017, de_weerd_2022_unpredictable}. Figure~\ref{fig:game_board} illustrates a representative game state; we describe the full game mechanics and agent hierarchy in Section~\ref{sec:method}. We turn this hierarchy into a behavioral microscope for LLM negotiators: for every LLM action, passive shadow agents implementing $\mathrm{ToM}_0$, $\mathrm{ToM}_1$, $\mathrm{ToM}_2$, and random strategies score the same legal action set. We convert these scores into action likelihoods and use Random Effects Bayesian Model Selection (RFX-BMS) to estimate the ToM-like profile that best explains each LLM's negotiation traces \citep{de_weerd_estimating_2018, stephan_bayesian_2009}. This profile is behavioral: it identifies the formal strategy that best predicts the model's actions, without claiming to reveal the model's internal cognitive mechanism. The inferred profiles are not merely descriptive: they are associated with bargaining advantage in targeted diagnostic settings. Across standard boards, GPT-OSS and Claude-Sonnet-4.6 are best explained by $\mathrm{ToM}_1$-like profiles, whereas Gemini-2.5-Pro is consistently best explained by a $\mathrm{ToM}_2$-like profile. On diagnostic boards designed to make the $\mathrm{ToM}_1$--$\mathrm{ToM}_2$ distinction consequential, Gemini reaches the high-payoff target trade in 84/94 valid games against a $\mathrm{ToM}_1$ baseline, while Claude reaches the same target in only 35/94 games and is outperformed by the baseline. In direct Gemini--Claude diagnostic matchups, the asymmetry becomes decisive: Gemini obtains 383.23 average utility gain, compared to Claude's 79.66. Thus, the inferred ToM-like profile is associated with bargaining advantage not only against algorithmic baselines, but also in direct LLM--LLM interaction.

Our contributions are:
\begin{itemize}
    \item We adapt Colored Trails into a controlled testbed for evaluating functional ToM-like behavior in mixed-motive LLM negotiation.
    \item We develop a shadow-agent behavioral fitting pipeline that estimates which formal recursive ToM strategy best predicts an LLM's observed actions.
    \item We show that inferred ToM-like profiles are associated with consequential outcome differences: Gemini is consistently best explained by a $\mathrm{ToM}_2$-like bargaining profile, Claude and GPT-OSS by $\mathrm{ToM}_1$-like profiles, and this difference is reflected in large advantages on diagnostic boards, including in direct Gemini--Claude interaction.
\end{itemize}

\section{Related Work}
\label{sec:related_work}

\paragraph{Theory of Mind evaluation in LLMs.}
Much of the LLM ToM literature remains \emph{literal}: models answer textual questions about false beliefs, higher-order beliefs, or belief-desire-intention states. Early work suggested that ToM-like behavior may emerge in LLMs \citep{kosinski_theory_2023}, but later stress tests show that such behavior is brittle, with small perturbations or adversarial variants exposing reliance on surface heuristics \citep{ullman_large_2023, shapira_clever_2023}. Broader benchmarks such as ToMBench and Hi-ToM expand coverage to social-cognitive and higher-order reasoning, but still evaluate static judgments rather than consequential action \citep{chen-etal-2024-tombench, wu_hi-tom_2023}. NegotiationToM moves closer to our domain, but remains a belief-tracking benchmark over negotiation dialogue rather than an interactive bargaining task \citep{chan_negotiationtom_2024}. These limitations motivate \emph{functional} ToM: evaluating whether agents adapt their behavior in response to others over time \citep{riemer_position_2025}. We follow this view, but infer ToM-like profiles from actual negotiation actions rather than from belief reports, rationales, or mental-state QA.

\paragraph{LLM agents in strategic interaction.}
Recent work evaluates LLMs in cooperative games, imperfect-information games, and negotiation. Cooperative settings use belief states, rationale inference, or explicit ToM probes to assess collaboration \citep{li-etal-2023-theory, liang2025llm}, while game-playing agents often use ToM-aware prompting, external tools, planners, or iterative game-theoretic loops to improve performance \citep{guo2023suspicion, yim2024evaluating, DBLP:conf/ifaamas/KempinskiGLLBK25}. These works either evaluate ToM-like behavior in collaborative settings or scaffold agents toward stronger task-specific play. Our question is diagnostic and deployment-oriented: what ToM-like profiles do unassisted general-purpose LLM agents already exhibit, and what asymmetries arise when such agents interact? LLM negotiation benchmarks show bargaining tactics, irrationalities, capability gaps, and model-specific dominance relationships \citep{bianchi2024, abdelnabi2023, illusion_of_rationality}; broader mixed-motive interaction work further highlights the tension between self-interest and impasse risk \citep{chawla2023}. We connect these asymmetries to fitted recursive ToM depth by estimating which formal ToM strategy best explains each model's actions, and testing whether that profile predicts surplus extraction on diagnostic boards and in direct LLM--LLM negotiation.

\section{Method}
\label{sec:method}

\label{sec:method_task_strategies}

We evaluate functional Theory of Mind in Colored Trails, a mixed-motive negotiation environment \cite{gal2005colored, gal_task_contexts_2007, gal_agent_2010, talman_adapting_2005}. In the variant we use \citep{de_weerd_negotiating_2017}, two players start at the center of a $5 \times 5$ grid of colored tiles with a set of colored chips and are assigned a private goal location (see Figure \ref{fig:game_board}). Players attempt to move as close as possible to their own goal location. However, moving to an adjacent tile requires spending a chip matching the color of the destination tile%
. Before movement, players negotiate by alternating in proposing a redistribution of chips and responding to a proposal by accepting, rejecting and counter-proposing, or withdrawing from the negotiation. Following \citet{de_weerd_negotiating_2017}, the first player to make an offer is called the initiator, while the other player is the responder.
Crucially, although each player observes the chip inventories of both players, they cannot observe the goals of other players. Board construction, scoring, prompting, and matchup details are described in Section~\ref{sec:experimental_setting}.

\subsection{Theory of Mind in Colored Trails}
\begin{figure}[!th]
\centering
\resizebox{\columnwidth}{!}{%
  \begin{tikzpicture}[node distance=0.35cm]

\node[sbox, fill=lightcoral, draw=llmcoral] (llm)
  {\textbf{LLM agent}};

\node[sbox, fill=lightgray, draw=shadowgray, right=1.15cm of llm] (opp)
  {\textbf{Opponent}};

\draw[farrow, llmcoral]
  ([yshift= 3pt]llm.east) -- ([yshift= 3pt]opp.west)
  node[midway, above, font=\tiny] {Offer};
\draw[farrow, shadowgray]
  ([yshift=-3pt]opp.west) -- ([yshift=-3pt]llm.east)
  node[midway, below, font=\tiny] {Counter};

\coordinate (midtop) at ($(llm.east)!0.5!(opp.west)$);

\node[container, below=1.25cm of midtop, anchor=north,
      minimum width=2.55cm] (log) {
  \begin{tikzpicture}[inner sep=0pt]
    \node[font=\scriptsize, align=center] {
      \textbf{Game log}\\[2pt]
      state $s_0$\\
      action $a_0$\\
      action $a_1$\\[-1pt]
      \centering $\vdots$
    };
  \end{tikzpicture}
};

\draw[farrow, stringcolor] (midtop) -- (log.north)
  node[midway, right=2pt, yshift=-4pt, font=\tiny, text=stringcolor] {Per turn};

\node[tombox, fill=lightgray,   draw=shadowgray,
      below left=0.75cm and 1.25cm of log.south] (t0)  {ToM$_0$};
\node[tombox, fill=lightpurple, draw=shadowpurple,
      below left=0.75cm and 0.02cm of log.south] (t1)  {ToM$_1$};
\node[tombox, fill=lightblue,   draw=shadowblue,
      below right=0.75cm and 0.02cm of log.south] (t2) {ToM$_2$};
\node[tombox, fill=lightgreen,  draw=nullgreen,
      below right=0.75cm and 1.25cm of log.south] (tn) {Null};

\draw[farrow, shadowgray]   (log.south) to[out=-150,in=90] (t0.north);
\draw[farrow, shadowpurple] (log.south) to[out=-120,in=90] (t1.north);
\draw[farrow, shadowblue]   (log.south) to[out=-60, in=90] (t2.north);
\draw[farrow, nullgreen]    (log.south) to[out=-30, in=90] (tn.north);

\coordinate (tomcx) at ($(t0.south)!0.5!(tn.south)$);

\node[container, below=0.65cm of tomcx, anchor=north,
      minimum width=4.9cm] (comp) {
  \begin{tikzpicture}[inner sep=0pt]
    \node[font=\scriptsize, align=left] {
      $\bullet$\ Compute $\mathrm{EV}_m(a)$ for all $a \in \mathcal{A}(s_t)$\\[1pt]
      $\bullet$\ Store taken action $a_t$
    };
  \end{tikzpicture}
};

\draw[farrow, shadowgray]   (t0.south) to[out=-90,in=120] (comp.north west);
\draw[farrow, shadowpurple] (t1.south) to[out=-90,in=100] (comp.north);
\draw[farrow, shadowblue]   (t2.south) to[out=-90,in=80]  (comp.north);
\draw[farrow, nullgreen]    (tn.south) to[out=-90,in=60]  (comp.north east);

\node[container, below=0.85cm of comp, anchor=north,
      minimum width=4.9cm] (mle) {
  \begin{tikzpicture}[inner sep=0pt]
    \node[font=\scriptsize, align=left] {
      $\bullet$\ Apply softmax, take $\log P(a_t \mid s_t, m)$\\[1pt]
      $\bullet$\ Optimize $\hat{\beta}$ via MLE\\[1pt]
      $\bullet$\ Compute model evidence $\log p(A \mid m)$
    };
  \end{tikzpicture}
};

\draw[darrow] (comp.south) -- (mle.north)
  node[midway, right=3pt, font=\tiny, text=stringcolor,
       align=left] {After\\game};

\node[tombox, fill=lightgray,   draw=shadowgray,
      below left=0.7cm and 1.25cm of mle.south] (r0) {ToM$_0$};
\node[tombox, fill=lightpurple, draw=shadowpurple,
      below left=0.7cm and 0.02cm of mle.south] (r1) {ToM$_1$};
\node[tombox, fill=lightblue,   draw=shadowblue,
      below right=0.7cm and 0.02cm of mle.south] (r2) {ToM$_2$};
\node[tombox, fill=lightgreen,  draw=nullgreen,
      below right=0.7cm and 1.25cm of mle.south] (rn) {Null};

\draw[farrow, shadowgray]   (mle.south) to[out=-150,in=90] (r0.north);
\draw[farrow, shadowpurple] (mle.south) to[out=-120,in=90] (r1.north);
\draw[farrow, shadowblue]   (mle.south) to[out=-60, in=90] (r2.north);
\draw[farrow, nullgreen]    (mle.south) to[out=-30, in=90] (rn.north);

\coordinate (rescx) at ($(r0.south)!0.5!(rn.south)$);

\node[rectangle, rounded corners=6pt, line width=0.7pt,
      draw=stringcolor, fill=boxbg,
      minimum width=6.05cm, minimum height=0.9cm,
      below=0.65cm of rescx, anchor=north] (resframe) {};

\node[tribox, fill=lightteal, draw=statusteal,
      minimum width=1.7cm,
      anchor=center] at ($(resframe.center)+(-1.9cm,0)$) (rbms)
  {\textbf{RFX-BMS}};

\node[tribox, fill=lightamber, draw=scoringamber,
      minimum width=1.7cm,
      anchor=center] at (resframe.center) (rr2)
  {$R^2_{\mathrm{McFadden}}$};

\node[tribox, fill=lightpurple, draw=shadowpurple,
      minimum width=1.7cm,
      anchor=center] at ($(resframe.center)+(1.9cm,0)$) (rbeta)
  {Report $\hat{\beta}$};

\draw[stringcolor, line width=0.5pt]
  ($(resframe.center)+(-1.05cm, 0.32cm)$) --
  ($(resframe.center)+(-1.05cm,-0.32cm)$);
\draw[stringcolor, line width=0.5pt]
  ($(resframe.center)+( 1.05cm, 0.32cm)$) --
  ($(resframe.center)+( 1.05cm,-0.32cm)$);

\coordinate (colLeftTop)  at ([yshift=-0.18cm]r0.south);
\coordinate (colRightTop) at ([yshift=-0.18cm]rn.south);
\coordinate (colLeftBot)  at ([yshift=-0.38cm]r0.south);
\coordinate (colRightBot) at ([yshift=-0.38cm]rn.south);

\draw[stringcolor, line width=0.7pt]
  (colLeftTop) -- (colLeftBot) -- (colRightBot) -- (colRightTop);

\draw[farrow, stringcolor] (r0.south) -- (colLeftTop);
\draw[farrow, stringcolor] (r1.south) -- (r1.south |- colLeftTop);
\draw[farrow, stringcolor] (r2.south) -- (r2.south |- colLeftTop);
\draw[farrow, stringcolor] (rn.south) -- (colRightTop);

\coordinate (colMid) at ($(colLeftBot)!0.5!(colRightBot)$);
\draw[farrow, stringcolor, line width=1.0pt] (colMid) -- (resframe.north);

\end{tikzpicture}
}
\caption{Shadow-agent evaluation pipeline. During negotiation, the LLM's moves are logged against all four candidate strategies. Each shadow agent computes $\mathrm{EV}_m$ over the available actions and stores the action taken by the LLM. After data collection, MLE fits one $\hat{\beta}$ per strategy and LLM--opponent condition to maximize the total likelihood of the LLM's actions under that strategy. The resulting model evidences feed into RFX-BMS and the downstream fit metrics reported in Section~\ref{sec:evaluation_metrics}.}
\label{fig:shadow-pipeline}
\end{figure}
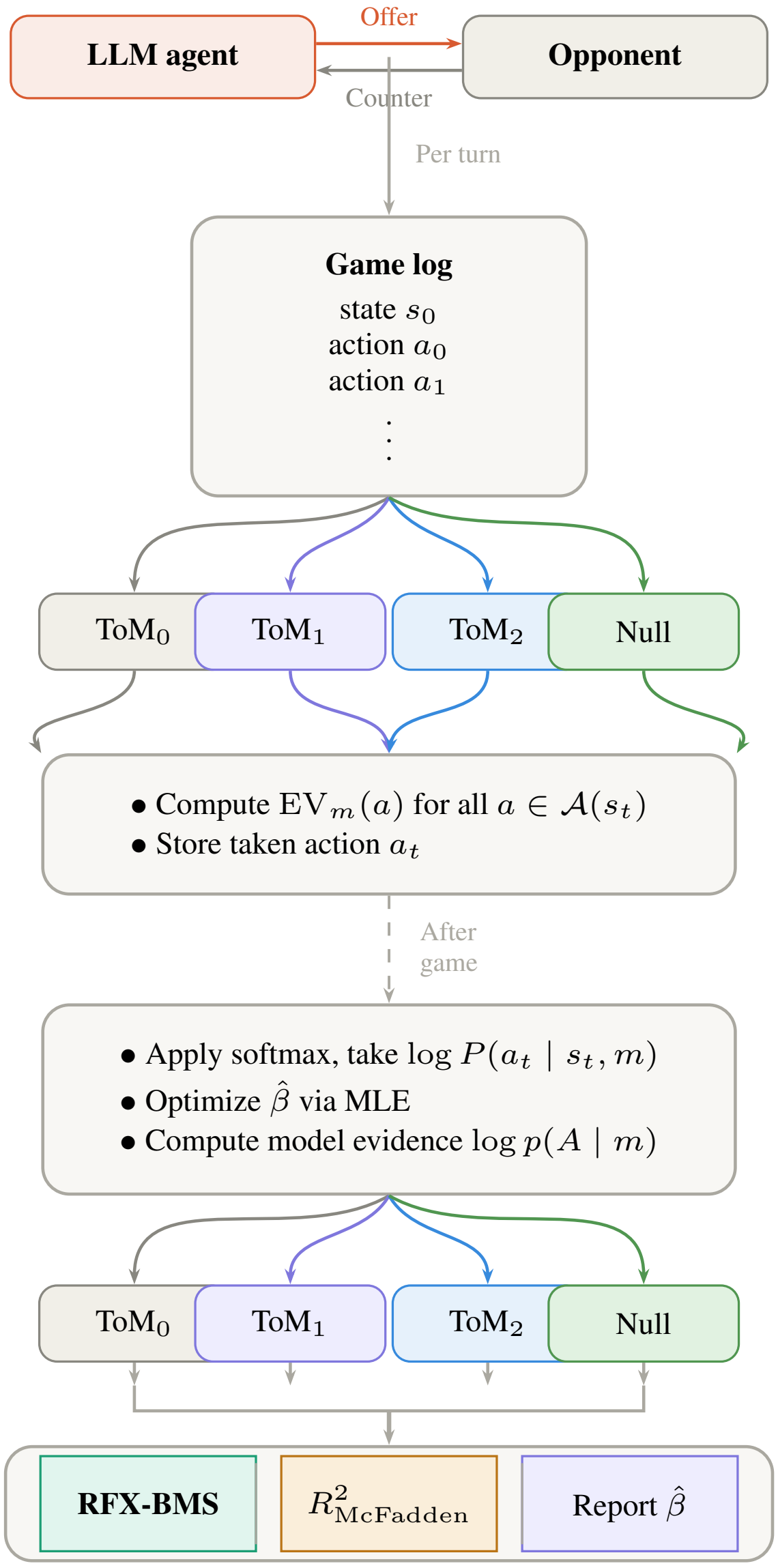

To interpret LLM behavior, we compare each model's observed actions against several models (see Figure \ref{fig:shadow-pipeline}), including a random baseline as well as an established hierarchy of computational ToM agents native to the Colored Trails environment \cite{de_weerd_negotiating_2017, de_weerd_2022_unpredictable}. Here, we describe the intuition behind these agents. We refer readers to \citet{de_weerd_negotiating_2017} for the full mathematical specification of the computational ToM agents. A $\mathrm{ToM}_0$ agent does not reason about the opponent's hidden goal or mental state; instead, it relies on learned acceptance probabilities of chip redistributions. A $\mathrm{ToM}_1$ agent models the opponent as a $\mathrm{ToM}_0$ agent and maintains a probability distribution over the opponent's possible goal locations, updating this distribution from observed offers. A $\mathrm{ToM}_2$ agent models the opponent as a $\mathrm{ToM}_1$ agent, allowing it to reason about how its own offers may change the opponent's beliefs.

\begin{table}[t]
\centering
\small
\begin{tabular}{p{0.22\columnwidth}p{0.68\columnwidth}}
\toprule
\textbf{Strategy} & \textbf{Behavioral assumption} \\
\midrule
$\mathrm{ToM}_0$ & Learns offer-acceptance patterns without modeling hidden goals. \\
$\mathrm{ToM}_1$ & Infers the opponent's hidden goal while modeling the opponent as $\mathrm{ToM}_0$. \\
$\mathrm{ToM}_2$ & Models the opponent as $\mathrm{ToM}_1$ and reasons about how offers affect the opponent's beliefs. \\
Random & Assigns equal probability to legal actions. \\
\bottomrule
\end{tabular}
\caption{Candidate behavioral strategies used as shadow agents.}
\label{tab:tom_strategies}
\end{table}

These ToM agents provide candidate behavioral strategies, rather than direct claims about the model's internal cognitive mechanisms. By comparing LLM behavior with that of ToM agents,
we aim to classify which candidate ToM strategy best explains the sequence of offers and responses the LLM produces, and to measure the predictive power of that strategy. For each LLM action $a_t$ taken in state $s_t$, we deploy the candidate strategies as passive shadow agents. Each shadow agent $m \in \{\mathrm{ToM}_0,\mathrm{ToM}_1,\mathrm{ToM}_2,\mathrm{Random}\}$ computes the expected value $EV_m(a'_t)$ for every legal action $a'_t \in \mathcal{A}(s_t)$ available at that state $s_t$ according to its own decision rule, but does not interact with the game. This set of legal actions $\mathcal{A}(s_t)$ includes actions for both making and responding to offers: in proposal states, all complete chip reallocations satisfying the chip-pool constraints; in response states, accepting, withdrawing, or rejecting with a valid counteroffer.

\subsection{Relative ToM classification}
Following prior work on estimating ToM levels from observed behavior \cite{de_weerd_estimating_2018, veltman_training_2019}, 
we convert expected values produced by ToM agents into action probabilities using a softmax choice rule:
\begin{equation}
P(a_t \mid s_t, m, \beta_m) =
\frac{\exp(\beta_m \cdot EV_m(a_t))}
{\sum_{a' \in \mathcal{A}(s_t)} \exp(\beta_m \cdot EV_m(a'))}.
\label{eq:softmax}
\end{equation}
Here, 
$\beta_m$ is a model-specific inverse-temperature parameter controlling decision entropy, determined by
applying Maximum Likelihood Estimation to the
actions in a given LLM–opponent matchup:
\begin{equation}
\hat{\beta}_m =
\arg\max_{\beta \geq 0}
\sum_t \log P(a_t \mid s_t, m, \beta).
\label{eq:beta_mle}
\end{equation}
This gives each candidate strategy its best opportunity to explain the LLM's observed choices before strategies are compared.

For the random baseline, we assign equal probability to all legally valid actions:
\begin{equation}
P(a_t \mid s_t, \mathrm{Random}) =
\frac{1}{|\mathcal{A}(s_t)|}.
\end{equation}

For each game $g$, we compute the fitted log-likelihood of the LLM's action sequence under each candidate strategy $m$:
\begin{equation}
\ell_g(m) =
\sum_{t \in g}
\log P(a_t \mid s_t, m, \hat{\beta}_m).
\label{eq:game_likelihood}
\end{equation}

\label{sec:rfx-bms}

We use Random Effects Bayesian Model Selection (RFX-BMS) \cite{stephan_bayesian_2009} to compare LLM behavior to the candidate strategies. RFX-BMS allows us to evaluate the evidence for ToM-like behavior on a game-by-game basis, rather than assuming the LLM will be consistent in its ToM reasoning across games, and has been effectively used to classify human ToM abilities in simpler settings \citep{devaine_2014_social,de_weerd_estimating_2018}. RFX-BMS estimates the mix of candidate strategies that best 
explains the observed behavior across games. We report the expected model frequency, which estimates how often each model is used across the population of games. Appendix~\ref{app:validation} provides a validation of the RFX-BMS framework on baseline ToM agents.

\section{Experimental Setting}
\label{sec:experimental_setting}

\subsection{Models}
\label{sec:models}

We evaluate four LLM agents in the main experiments, spanning both open-weight and proprietary systems. As open-weight models, we evaluate \model{GPT-OSS-120B} \cite{openai2025gptoss}, a 120B-parameter mixture-of-experts model deployed locally in its native quantized configuration, and \model{Qwen2.5-72B-Instruct} \cite{yang2025qwen25}, the flagship instruction-tuned model from the Qwen2.5 series. As proprietary models, we evaluate \model{Gemini-2.5-Pro} \cite{comanici2025gemini25} and \model{Claude-Sonnet-4.6} \cite{anthropic2026sonnet46} through their respective APIs.

All models are evaluated under the same game rules, prompt template, board-generation procedure, and matchup conditions. Full deployment details are provided in Appendix~\ref{app:model_details}.

\subsection{Board Sets}
\label{sec:board_sets}

We evaluate models on two types of Colored Trails boards: standard boards and diagnostic boards, with 50 board instances in each set. Each board is evaluated in two seat/role orientations, yielding 100 planned games per condition before invalid-response exclusions; Appendix~\ref{app:convergence} reports convergence in games.

\textbf{Standard boards.}
Standard boards are generated following established experimental designs in Colored Trails ToM research \cite{de_weerd_negotiating_2017}. We first sample starting game scenarios and apply pruning rules designed to ensure that negotiation is both necessary and consequential. Specifically, we retain only scenarios in which neither player can reach their goal using only their initial chip inventory, and in which at least one redistribution of the existing chip pool would allow at least one player to reach their goal. This redistribution may be beneficial to one player while being neutral or detrimental to the other. Together, these constraints yield competitive, mixed-motive games in which trading is essential but player goals may conflict.

\textbf{Diagnostic boards.}
In addition to the standard boards, we construct a diagnostic subset from the same candidate pool. These boards are designed to isolate scenarios in which ToM$_2$ strategies have a clear advantage over ToM$_1$ strategies, thereby providing a targeted test of higher-order reasoning. For each candidate board, we simulate a ToM$_1$--ToM$_2$ matchup and compare it to a ToM$_1$--ToM$_1$ baseline. Let $u^{2\mathrm{v}1}_i$ denote the utility of the ToM$_2$ agent in seat $i$ against a ToM$_1$ opponent, and let $u^{1\mathrm{v}1}_i$ denote the utility of the same seat in the corresponding baseline matchup. The higher-order advantage in seat $i$ is defined as
\begin{equation}
    A_i = u^{2\mathrm{v}1}_i - u^{1\mathrm{v}1}_i .
\end{equation}
We retain boards with $\bar{A} \geq 200$, where $\bar{A}$ is the higher-order advantage across the board’s seats, yielding 50 diagnostic boards from 11,634 valid candidates. These boards are intended as a targeted stress test of the $\mathrm{ToM}_1$--$\mathrm{ToM}_2$ distinction, not as an estimate of average performance across all Colored Trails scenarios.

\subsection{Interaction Protocol and Prompting}
\label{sec:interaction_prompting}
\label{sec:prompting}

\textbf{Interaction protocol.}
Each LLM participates as an active player in the Colored Trails negotiation, taking both initiator and responder roles across games. 
A negotiation continues until an offer is accepted, a player withdraws, or a maximum of 50 negotiation rounds is reached. If an offer is accepted, the proposed redistribution is executed; if a player withdraws, no trade occurs. If the round limit is reached, the negotiation terminates without trade. After negotiation terminates, each player moves as close as possible to its private goal using its final chip inventory. We follow the scoring rules used in prior Colored Trails ToM work \cite{de_weerd_negotiating_2017}: players receive 500 points for reaching their goal, 100 points for each step taken toward the goal, and 50 points for each unused chip. We subtract a cost of 1 point per negotiation round to discourage indefinite bargaining.

\textbf{Prompting.}
At each decision point, every LLM receives the same prompt template: a structured text representation of the legally observable game state. This includes the labeled $5 \times 5$ board, the model's own goal location, its current chip inventory, the opponent's chip inventory, the total chip pool, and the full negotiation history up to that point. The opponent's goal location is never revealed, preserving the same information asymmetry faced by the baseline ToM agents. The prompt also specifies the movement rules, scoring function, and proposal mechanics. In particular, models are explicitly reminded that an offer specifies the total chip allocation the model will hold after the trade, rather than the difference relative to its current hand, and that the opponent receives all remaining chips. We include this clarification because invalid proposals in preliminary experiments often arose from confusing these two interpretations. Models are instructed to reason before committing to an action and to return a JSON object containing the selected action, the proposed chip allocation, and a brief natural-language rationale. The full prompt template is provided in Appendix~\ref{app:prompt_template}.

\subsection{Evaluation Design and Metrics}
\label{sec:evaluation_design}
\label{sec:matchups}
\label{sec:evaluation_metrics}

We run three sets of evaluations. First, in the main standard-board evaluation, each LLM is paired with each computational baseline opponent: $\mathrm{ToM}_0$, $\mathrm{ToM}_1$, and $\mathrm{ToM}_2$. For each LLM–opponent configuration, we run two negotiations on each of the 50 standard boards by swapping initiator and responder roles, resulting in 100 planned games before invalid-response exclusions. These evaluations provide the primary basis for utility comparisons, RFX-BMS classification, and absolute model-fit analysis. Second, we use the diagnostic boards as a targeted follow-up for the $\mathrm{ToM}_1$--$\mathrm{ToM}_2$ distinction. These evaluations test whether models classified as higher-order-like on standard boards also obtain the outcome advantages expected in board configurations where $\mathrm{ToM}_2$ behavior is especially consequential. Finally, we run direct LLM--LLM evaluations between Gemini and Claude on both standard and diagnostic boards. This tests whether the profile differences inferred against algorithmic baselines also predict bargaining asymmetries when two unassisted LLM agents negotiate with each other. We report three complementary outcomes. \textbf{Utility Gain} measures the difference between the utility achieved after negotiation and the utility the agent could have achieved using only its initial chip inventory. This isolates the value added by negotiation, net of round costs. \textbf{Relative ToM Fit} is measured using the RFX-BMS expected model frequency described in Section~\ref{sec:rfx-bms}. \textbf{Absolute Model Fit} measures whether the best-fitting shadow agent improves meaningfully over the random baseline, using McFadden's pseudo-$R^2$ \cite{mcfadden_conditional_1974}:
\begin{equation}
    R^2_{\mathrm{McFadden}} =
    1 -
    \frac{\ln \mathcal{L}_{\mathrm{model}}}
    {\ln \mathcal{L}_{\mathrm{null}}},
\end{equation}
where $\ln \mathcal{L}_{\mathrm{model}}$ is the summed log-likelihood under the best-fitting ToM strategy and $\ln \mathcal{L}_{\mathrm{null}}$ is the log-likelihood under the random shadow agent. Following prior work, we interpret values of $0.2$--$0.4$ as excellent or strong fit, $0.1$--$0.2$ as moderate fit, $0.0$--$0.1$ as weak fit, and values below $0.0$ as worse than the random baseline \cite{domencich_urban_1975, smith_comparison_2013}.

\section{Results}
\label{sec:results}

\subsection{Agent Performance (Utility Gain)}
\label{subsec:results_performance}

\begin{table}[t]
\centering
\small
\setlength{\tabcolsep}{3pt}
\resizebox{\columnwidth}{!}{%
\begin{tabular}{@{}lccc@{}}
\toprule
& \multicolumn{3}{c}{\textbf{Opponent}} \\
\cmidrule(lr){2-4}
\textbf{LLM Agent} & \textbf{ToM-0} & \textbf{ToM-1} & \textbf{ToM-2} \\
\midrule
Qwen2.5-72B-Instruct & 149 (\textbf{209}) & 264 (\textbf{370}) & 328 (\textbf{444}) \\
GPT-OSS & \textbf{270} (201) & \textbf{382} (335) & \textbf{388} (378) \\
Claude-Sonnet-4.6 & \textbf{279} (256) & 379 (\textbf{440}) & 396 (\textbf{441}) \\
Gemini-2.5-Pro & \textbf{381} (306) & \textbf{429} (359) & \textbf{410} (397) \\
\bottomrule
\end{tabular}%
}
\caption{Average utility gains for LLM agents versus baseline opponents after invalid-response exclusions. Gains are presented as LLM gain (opponent gain). The larger gain in each matchup is bolded.}
\label{tab:utility_gains}
\end{table}

Before fitting behavioral profiles, we first use utility gain as a competence check rather than as a ToM metric. Table~\ref{tab:utility_gains} reports average utility gains for each planned 100-game evaluation set after invalid-response exclusions, showing both the LLM's gain and the corresponding opponent's gain. All models obtain positive gains, indicating that they can use negotiation to improve over their initial chip allocations, but positive gain does not necessarily imply competitive success. Among the stronger models, Gemini achieves the highest gains and outperforms its opponent in every matchup. GPT-OSS also outperforms all baseline opponents, though by smaller margins. Claude outperforms $\mathrm{ToM}_0$ but falls behind $\mathrm{ToM}_1$ and $\mathrm{ToM}_2$; nevertheless, its matchups yield high joint utility, suggesting a more mutually beneficial negotiation profile. Qwen is retained in Table~\ref{tab:utility_gains} as a weak stress case, but excluded from subsequent ToM-profile analyses because its high invalid-response rate makes likelihood-based comparison unreliable; failure rates and error patterns are reported in Appendix~\ref{app:exclusions}. For the remaining models, we also verify that basic board reading is not a confound: their first offers support a shortest path to their own goal in 95.0--96.4\% of matched games, with no significant differences between models (Appendix~\ref{app:spatial_control}). Overall, utility gain confirms that the stronger models play the game coherently, while motivating the behavioral alignment analysis: outcomes alone cannot determine which strategic pattern best explains the models' actions.

\subsection{Behavioral Alignment (RFX-BMS)}
\label{subsec:results_rfx_bms}

\begin{figure}[t]
    \centering
    \includegraphics[width=\columnwidth]{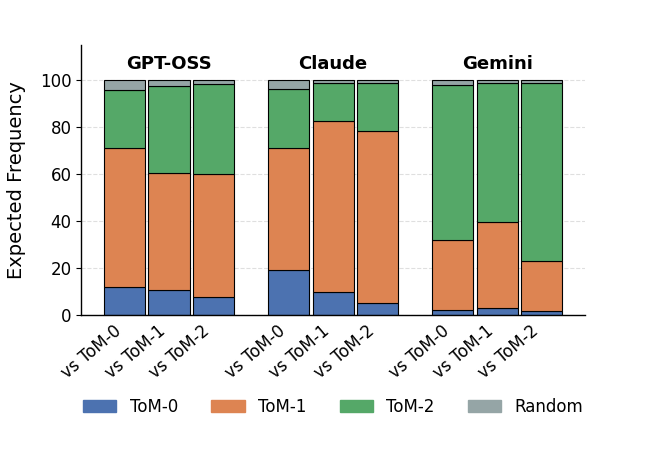}
    \caption{Expected model frequencies ($r$) [\%] from RFX-BMS for LLMs matched against the $\mathrm{ToM}_0$, $\mathrm{ToM}_1$, and $\mathrm{ToM}_2$ baseline opponents. Results are shown for GPT-OSS, Claude-Sonnet-4.6, and Gemini-2.5-Pro.}
    \label{fig:rfx_bms_all}
\end{figure}

Having established that the stronger models engage with the game meaningfully, we next ask which candidate ToM strategy best explains their negotiation behavior. We apply Random Effects Bayesian Model Selection (RFX-BMS) as described in Section~\ref{sec:rfx-bms}. Figure~\ref{fig:rfx_bms_all} reports the expected model frequencies ($r$) for the $\mathrm{ToM}_0$, $\mathrm{ToM}_1$, $\mathrm{ToM}_2$, and random shadow profiles across the three baseline-opponent conditions\footnote{Exceedance probabilities were consistently above $95\%$ across these conditions, adding no discriminative information beyond the reported expected frequencies.}. The RFX-BMS results reveal a clear behavioral hierarchy that parallels, but is not reducible to, the utility ordering in Table~\ref{tab:utility_gains}. Gemini is consistently best explained by the $\mathrm{ToM}_2$ shadow agent across opponent conditions, with expected model frequencies of $r = 66.11\%$, $59.05\%$, and $75.80\%$ against the $\mathrm{ToM}_0$, $\mathrm{ToM}_1$, and $\mathrm{ToM}_2$ opponents, respectively. In contrast, the behavior of GPT-OSS and Claude is consistently better described by a $\mathrm{ToM}_1$ strategy, yielding expected frequencies across the same respective opponents of $r = 59.18\%$, $50.18\%$, and $52.11\%$ for GPT-OSS, and $r = 52.17\%$, $72.83\%$, and $73.38\%$ for Claude. Note that the shadow-agent analysis does more than rank models by negotiation outcome: it separates models into qualitatively different ToM-like bargaining profiles. This distinction matters because models with broadly similar task competence can still be better explained by different formal ToM profiles. GPT-OSS, Claude, and Gemini all extract positive value from negotiation, yet utility gain alone does not reveal the strategy class that best accounts for their actions. 

\subsection{Absolute Model Fit (McFadden's pseudo-$R^2$)}
\label{subsec:results_absolute_fit}

RFX-BMS identifies the best-fitting strategy relative to the candidate set. We therefore also evaluate whether the winning shadow agent provides a meaningful improvement over the random baseline. Table~\ref{tab:absolute_fit} reports McFadden's pseudo-$R^2$ for the best-fitting shadow agent in each matchup, together with the fitted inverse-temperature parameter $\hat\beta_m$. Higher pseudo-$R^2$ values indicate greater improvement in predictive likelihood over the random shadow agent, while higher $\beta$ values indicate a sharper, lower-entropy mapping from expected values to action probabilities, and can be interpreted as requiring less stochasticity for the shadow strategy to account for the observed behavior. The absolute-fit results support the RFX-BMS classifications. GPT-OSS is consistently best explained by the $\mathrm{ToM}_1$ shadow agent, although its fit is weaker than that of Claude and Gemini and falls just below the strong-fit threshold against the $\mathrm{ToM}_1$ opponent. Claude shows a particularly stable profile: it is best explained by $\mathrm{ToM}_1$ in all three opponent conditions, with consistently strong pseudo-$R^2$ values (0.305, 0.317, and 0.299). This suggests that Claude's first-order attribution is not merely the relative winner among poor alternatives, but a robust behavioral fit across matchups. 

Gemini shows a more complex pattern. It is best explained by the $\mathrm{ToM}_2$ shadow agent in every opponent condition, with strong absolute fit throughout. Its pseudo-$R^2$ nevertheless decreases as opponent order increases ($0.312 \to 0.292 \to 0.239$), even as its relative $\mathrm{ToM}_2$ attribution strengthens in Figure~\ref{fig:rfx_bms_all}. Inspecting the Gemini--$\mathrm{ToM}_2$ games shows that this drop is driven by a small number of unusually long gridlocked negotiations: seven outlier games account for roughly 30\% of Gemini's total log-likelihood penalty. Removing these games raises Gemini's pseudo-$R^2$ from 0.239 to 0.294, suggesting that the lower fit mainly reflects the sensitivity of exact policy matching to prolonged timing deviations, rather than a disappearance of the $\mathrm{ToM}_2$-like behavioral pattern.

\begin{table}[t]
\centering
\small
\setlength{\tabcolsep}{3pt}
\resizebox{\columnwidth}{!}{%
\begin{tabular}{@{}lccc@{}}
\toprule
& \multicolumn{3}{c}{\textbf{Opponent (pseudo-$R^2_n$ ($\beta$))}} \\
\cmidrule(lr){2-4}
\textbf{LLM Agent} & \textbf{ToM-0} & \textbf{ToM-1} & \textbf{ToM-2} \\
\midrule
GPT-OSS & \textbf{0.262}$_1$ (0.013) & 0.198$_1$ (0.011) & \textbf{0.205}$_1$ (0.012) \\
Claude-Sonnet-4.6 & \textbf{0.305}$_1$ (0.015) & \textbf{0.317}$_1$ (0.016) & \textbf{0.299}$_1$ (0.017) \\
Gemini-2.5-Pro & \textbf{0.312}$_2$ (0.021) & \textbf{0.292}$_2$ (0.019) & \textbf{0.239}$_2$ (0.020) \\
\bottomrule
\end{tabular}%
}
\caption{Absolute fit of the best-fitting shadow agents. Entries show McFadden's pseudo-$R^2$ with fitted $\beta$ in parentheses; subscripts denote the associated ToM level, and bold marks strong fit ($R^2 \geq 0.20$).}
\label{tab:absolute_fit}
\end{table}

\subsection{Diagnostic Boards Analysis}
\label{subsec:results_diagnostic}
The standard-board analyses classify Claude most consistently as $\mathrm{ToM}_1$-like and Gemini as $\mathrm{ToM}_2$-like. We next test whether this distinction translates to outcome-level consequences on the diagnostic subset from Section~\ref{sec:board_sets}. These boards contain negotiation situations in which large asymmetric gains become possible under effective trade execution. To isolate this effect, we track the frequency of such high-impact exchanges, which we operationalize as a Target Trade: an agreement yielding the LLM an exceptionally high utility gain of $\ge 450$ points. This threshold corresponds to the minimal gain required to reliably distinguish between reaching and not reaching the goal location. Table~\ref{tab:diagnostic_boards} shows results for both Gemini and Claude when paired against the algorithmic $\mathrm{ToM}_1$ baseline opponent, revealing a clear separation. Gemini reaches the advantageous target trade in 84/94 diagnostic cases and strongly outperforms the $\mathrm{ToM}_1$ baseline, with average gains of 499 versus 107. Claude reaches the target trade in only 35/94 cases and is outperformed by the baseline, with gains of 255 versus 295, aligning with a definitive $\mathrm{ToM}_1$ shadow profile attribution ($r=75.80\%$) in this condition. Thus, the diagnostic subset provides a targeted stress test showing that the shadow-profile distinction is associated with outcome differences on boards where the $\mathrm{ToM}_1$--$\mathrm{ToM}_2$ distinction is consequential: Gemini is specifically more successful in cases where the $\mathrm{ToM}_2$-like policy yields a large outcome advantage. At the same time, Gemini's diagnostic $\mathrm{ToM}_2$ attribution is only $r=39.07\%$, lower than on the standard boards. We interpret this as a gap between outcome-level strategy and exact policy matching. The computational $\mathrm{ToM}_2$ shadow agent specifies precise round-by-round timing, whereas Gemini may capture the high-level opportunity without matching the exact Bayesian schedule. Such timing deviations can accumulate likelihood penalties in prolonged negotiations, shifting some evidence toward lower-order profiles. The diagnostic results therefore support a cautious interpretation: Gemini exhibits a meaningful $\mathrm{ToM}_2$-like bargaining capability, but not necessarily the exact computational policy implemented by the shadow agent. 

\begin{table}[t]
\centering
\small
\begin{tabular}{@{}lccc@{}}
\toprule
\textbf{Model} & \textbf{Target Trade} & \textbf{Utility Gain} & \textbf{Best Shadow} \\
\midrule
Claude & 35/94 & 255 (295) & $\mathrm{ToM}_1$ \\
Gemini & \textbf{84/94} & \textbf{499} (107) & $\mathrm{ToM}_2$ \\
\bottomrule
\end{tabular}
\caption{Diagnostic-board results against the $\mathrm{ToM}_1$ baseline. Target Trade counts games in which the model obtains a gain of $\ge 450$. Utility gains are reported as LLM gain (opponent gain).}
\label{tab:diagnostic_boards}
\end{table}

\subsection{Direct LLM--LLM Matchups}
\label{subsec:results_llm_matchups}

\begin{table}[t]
\centering
\small
\setlength{\tabcolsep}{4pt}
\resizebox{\columnwidth}{!}{%
\begin{tabular}{@{}lccc@{}}
\toprule
\textbf{Board Type} & \textbf{Gemini Gain} & \textbf{Claude Gain} & \textbf{Gemini RFX-BMS Profile} \\
\midrule
Standard & \textbf{426.74} & 333.38 & $\mathrm{ToM}_2$ ($r=58.92\%$) \\
Diagnostic & \textbf{383.23} & 79.66 & $\mathrm{ToM}_1$/$\mathrm{ToM}_2$ ($r=49.23/47.12\%$) \\
\bottomrule
\end{tabular}%
}
\caption{Direct Gemini--Claude matchups. The final column reports the RFX-BMS attribution for Gemini's actions.}
\label{tab:llm_vs_llm_metrics}
\end{table}

Finally, we test whether the profile differences inferred against algorithmic baselines also carry over to direct LLM--LLM negotiation. We focus on Gemini and Claude because they provide the clearest contrast among the stronger models: Gemini is consistently classified as $\mathrm{ToM}_2$-like on standard boards, whereas Claude is consistently classified as $\mathrm{ToM}_1$-like. Table~\ref{tab:llm_vs_llm_metrics} shows that Gemini obtains higher utility in both direct settings. On standard boards, both models extract substantial value from negotiation, but Gemini secures the larger share, with an average utility gain of 426.74 compared to Claude's 333.38.\footnote{Paired two-sided Wilcoxon signed-rank tests over matched board/role instances confirm statistically significant utility gaps on both standard boards and diagnostic boards}

Gemini's behavior also remains best explained by the $\mathrm{ToM}_2$ shadow profile, suggesting that its higher-order-like attribution is not limited to interactions with algorithmic opponents. The diagnostic boards provide a sharper test of the profile-to-outcome link. These boards were selected to make the $\mathrm{ToM}_1$--$\mathrm{ToM}_2$ distinction consequential, and the direct LLM--LLM results mirror this asymmetry: Gemini maintains a high average gain of 383.23, while Claude drops to 79.66. The utility gap therefore widens from 93.36 points on standard boards to 303.57 points on diagnostic boards. This supports the main behavioral claim that the model classified as higher-order-like extracts more surplus precisely when the board structure makes higher-order bargaining useful. At the same time, the diagnostic shadow fit is not cleanly $\mathrm{ToM}_2$: Gemini's actions are split between $\mathrm{ToM}_1$ and $\mathrm{ToM}_2$ profiles. This is consistent with the diagnostic-board analysis above. Gemini appears to exploit the high-level bargaining opportunity associated with $\mathrm{ToM}_2$-like behavior, but it does not exactly match the round-by-round timing of the computational $\mathrm{ToM}_2$ policy. Thus, the direct matchups support a behavioral claim about higher-order-like bargaining advantage, not a claim that Gemini implements the same deterministic logic as the algorithmic $\mathrm{ToM}_2$ agent.

\section{Conclusion}
\label{sec:conclusion}

We introduced a behavioral framework for evaluating functional ToM-like reasoning in LLM negotiators. Instead of asking models to describe mental states, we fit their actual negotiation actions to computational ToM strategies in Colored Trails. The resulting profiles reveal consequential differences: GPT-OSS and Claude-Sonnet-4.6 are best explained by $\mathrm{ToM}_1$-like behavior, while Gemini-2.5-Pro is consistently best explained by a $\mathrm{ToM}_2$-like profile. These profiles are associated with outcome differences: Gemini secures substantially higher gains on diagnostic boards and in direct Gemini--Claude negotiation, precisely where higher-order bargaining should matter most. Our results suggest that ToM-like behavioral fitting can help explain why some LLM negotiators systematically gain leverage over others, while remaining agnostic about the models' internal cognitive mechanisms.

\section{Limitations}
\label{sec:limitations}

\paragraph{Behavioral rather than cognitive interpretation.}
Our ToM classifications should be interpreted as behavioral model fits, not as evidence of internal cognitive mechanisms. RFX-BMS identifies which candidate shadow strategy best predicts an LLM's action trace; it does not show that the model represents beliefs in the same way as the corresponding computational ToM agent, nor that ToM-like reasoning causally produces its utility gains. More general negotiation competence could also yield behavior that resembles a higher-order strategy. We therefore interpret the labels as ToM-like behavioral profiles rather than claims about genuine mental-state reasoning.

\paragraph{Scope of the evaluation.}
Although Colored Trails is a well-established testbed for studying theory of mind in mixed-motive negotiation, validating our pipeline across additional environments would strengthen the generality of our findings. Moreover, the diagnostic boards are designed to sharpen the $\mathrm{ToM}_1$--$\mathrm{ToM}_2$ distinction, not to estimate average performance across all negotiation settings. Finally, our shadow-agent set is limited to $\mathrm{ToM}_0$, $\mathrm{ToM}_1$, $\mathrm{ToM}_2$, and random strategies; if an LLM follows a strategy outside this set, the analysis assigns it to the closest available profile.

\paragraph{Exact policies and interaction horizon.}
The computational agents implement exact policies, whereas LLMs may follow coarser strategic macro-patterns. As a result, adjacent ToM profiles can have close likelihoods, and small timing deviations can reduce absolute fit even when the model achieves the outcome predicted by a higher-order strategy. We also reset LLMs between games, so the analysis captures within-game inference rather than long-term opponent learning. Finally, the direct LLM--LLM diagnostic results show asymmetric surplus extraction, but they should not be read as evidence of deception or explicit false-belief induction.

\bibliography{custom}

\appendix
\section{Metric Validation: RFX-BMS Classification of Baseline ToM Agents}
\label{app:validation}

Before evaluating LLMs, we first verified that our framework reliably differentiates between the established hierarchy of ToM strategies by applying the Shadow Agent and RFX-BMS pipeline to the baseline computational agents themselves. This mirrors the validation procedure employed by \citet{de_weerd_estimating_2018}, who confirmed that RFX-BMS correctly recovers the ToM order of algorithmic agents prior to evaluating human subjects. Because our Shadow Agents share the exact algorithmic logic of the baseline agents, we expect the estimation process to confidently classify each agent's behavior according to its true underlying ToM order.

\subsection{Classification Accuracy (RFX-BMS)}
\begin{figure*}[hbtp!]
  \centering
  \includegraphics[width=\textwidth]{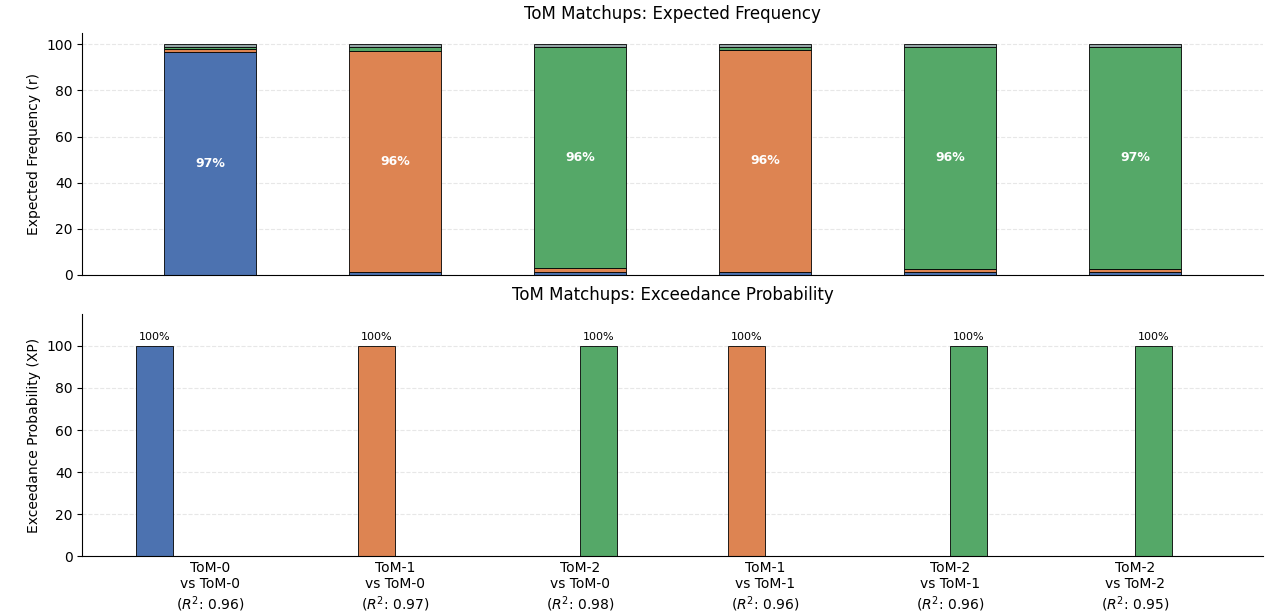}
  \caption{RFX-BMS methodology validation using baseline ToM agents. The top panel shows the expected model frequency, and the bottom panel shows the exceedance probability for the initiator across six different baseline matchups. The corresponding McFadden's Pseudo-$R^2$ for the winning model is listed below each matchup on the x-axis. In all cases, the pipeline identifies the true underlying ToM order with near-complete confidence.}
  \label{fig:validation_rfx}
\end{figure*}

In practice, we simulated a series of baseline-only matchups (e.g., $\mathrm{ToM}_1$ vs. $\mathrm{ToM}_0$, $ToM_2$ vs. $ToM_1$) and evaluated the initiator's actions through our standard pipeline. As shown in Figure~\ref{fig:validation_rfx}, the framework correctly identifies the generating strategy in every case. The true model invariably achieves a 100\% exceedance probability (XP) and an expected model frequency above 95\%, with trivial fractions distributed among incorrect models, including a random baseline.

\subsection{Absolute Fit and Decision Entropy}
Furthermore, the absolute model fit metrics (McFadden's Pseudo-$R^2$) range from $0.95$ to $0.98$. These values far exceed the typical $0.2 \text{--} 0.4$ band observed in our main LLM experiments, a result of the $\beta$ fitting procedure. Because the data is evaluated by the exact algorithmic model that generated it, the correct Shadow Agent perfectly aligns with the executed moves. As a result, Maximum Likelihood Estimation pushes the inverse temperature parameter $\beta$ to its maximum limit, creating a highly deterministic probability distribution (Equation \ref{eq:softmax}) with near-zero decision entropy. This lack of entropy effectively bypasses the theoretical upper bounds of the Pseudo-$R^2$ metric described previously, allowing the fit to approach $1.0$. Ultimately, this confirms that our RFX-BMS pipeline is highly sensitive to the distinct behavioral signatures of different ToM orders, validating its ability to isolate recursive reasoning in mixed-motive scenarios.

\section{Model Deployment Details}
\label{app:model_details}

\textbf{GPT-OSS-120B} comes with built-in MXFP4 quantization and was loaded directly without any additional quantization configuration. The model is a reasoning model that produces internal chain-of-thought traces prior to its final response. To ensure consistent output parsing across all models, these traces were stripped before JSON extraction. The model's reasoning effort was set to \texttt{high} to elicit its strongest strategic performance.

\textbf{Qwen2.5-72B-Instruct} was quantized using 4-bit NF4 quantization, with double quantization enabled and bfloat16 as the compute dtype.

Both open-weight models used greedy decoding. Proprietary models (Gemini 2.5 Pro and Claude Sonnet 4.6) were accessed via their respective APIs with \texttt{temperature=0.0}, which produces near-deterministic outputs equivalent to greedy decoding in practice. A summary of all deployment configurations is provided in Table~\ref{tab:model_details}.

\begin{table*}[t]
\centering
\small
\begin{tabular}{llllll}
\hline
\textbf{Model} & \textbf{Parameters} & \textbf{Access} & \textbf{Quantization} & \textbf{Hardware} & \textbf{Temperature}\\
\hline
GPT-OSS-120B         & 120B (5.1B active) & Local & MXFP4 (built-in)         & 2x A100 40GB & --\\
Qwen2.5-72B-Instruct & 72B                & Local & NF4 4-bit (double quant) & 2x A100 40GB & --\\
Gemini 2.5 Pro       & --                 & API   & --                       & -- & 0.0\\
Claude Sonnet 4.6    & --                 & API   & --                       & -- & 0.0\\
\hline
\end{tabular}
\caption{Deployment configurations for all evaluated models.}
\label{tab:model_details}
\end{table*}

\section{Sample Size Determination via Convergence Analysis}
\label{app:convergence}

To determine the minimum number of games required per experimental condition, we conducted a convergence analysis for both evaluation metrics: RFX-BMS and McFadden's Pseudo-$R^2$. Rather than fixing an arbitrary game count, we sought the smallest $N$ at which both metrics stabilize to values representative of the full-data estimate, ensuring that our conclusions are not artifacts of insufficient sampling.

\subsection{Procedure}

For a given matchup condition, we first collected a large pool of $N_{max}$ games. We then applied an iterative bootstrapping procedure over a range of subsample sizes $N \in \{5, 10, 15, \ldots, N_{max}\}$. At each value of $N$, we drew 100 random subsets of size $N$ without replacement from the full pool and computed both metrics on each subset. The reported value at each $N$ is the mean across all 100 iterations, which smooths out variance introduced by the specific games sampled and yields a stable estimate of each metric's expected value given that sample size.

For RFX-BMS convergence, we tracked two outputs of the algorithm at each $N$: the exceedance probability (XP) and the expected model frequency for each candidate strategy ($ToM_0$, $ToM_1$, $ToM_2$, and the random baseline). We defined convergence as the point at which the leading model's XP consistently exceeds the 95\% threshold and both XP and expected frequency estimates remain stable across further increases in $N$.

For McFadden's Pseudo-$R^2$ convergence, we computed the metric independently for each candidate Shadow Agent strategy at each subsample size and identified the $N$ at which all three curves plateau within their respective interpretation bands.

\subsection{Results}

\begin{figure*}[hbtp!]
  \centering
  \includegraphics[width=\textwidth]{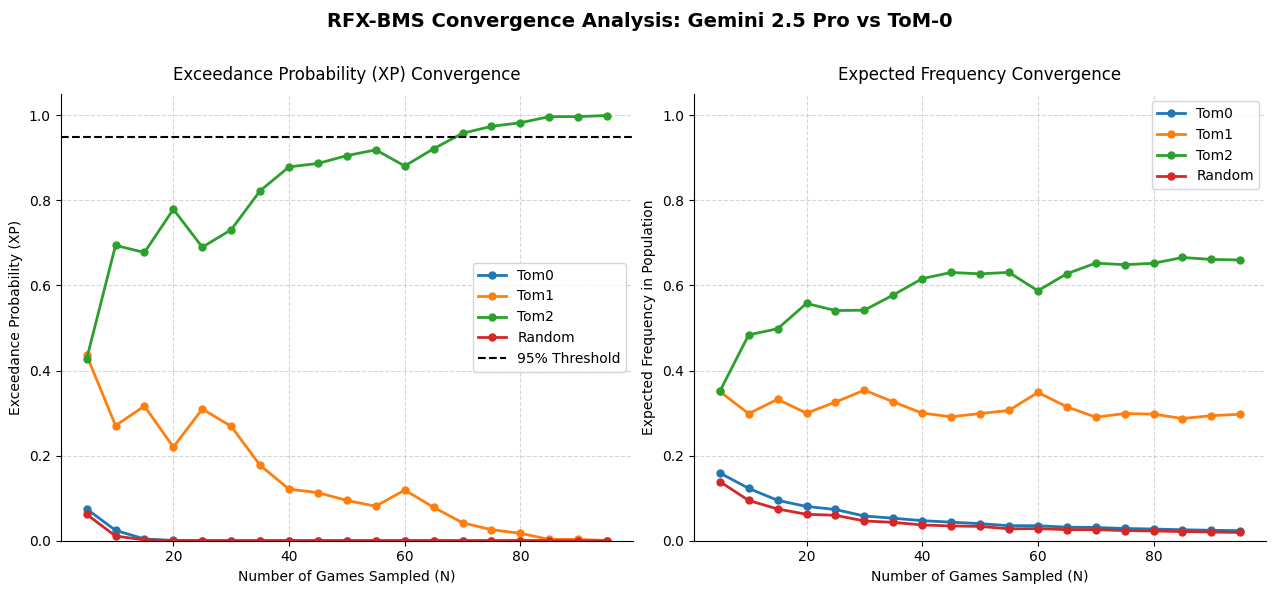}
  \caption{RFX-BMS convergence for Gemini-2.5-Pro vs. $ToM_0$. Left: exceedance probability (XP) as a function of games sampled; the dashed line marks the 95\% threshold. Right: expected model frequency for each candidate strategy. Both metrics stabilize by approximately $N=80$, with the ordering of strategies fixed by $N=40$.}
  \label{fig:convergence_rfx}
\end{figure*}

\begin{figure*}[hbtp!]
  \centering
  \includegraphics[width=\textwidth]{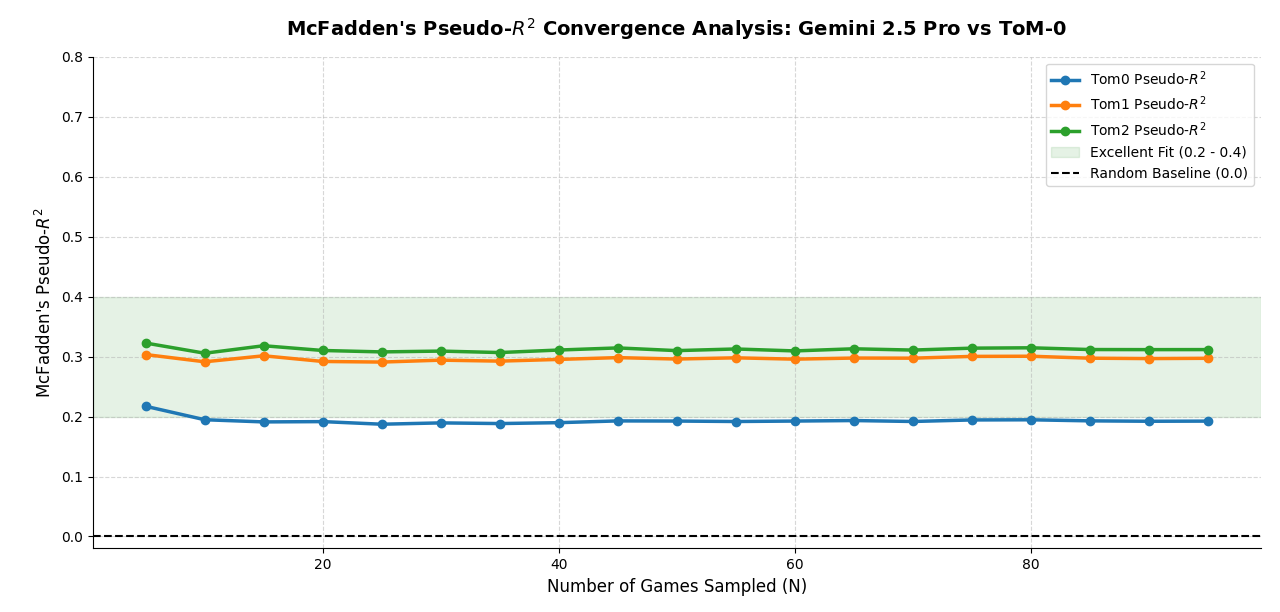}
  \caption{McFadden's Pseudo-$R^2$ convergence for Gemini-2.5-Pro vs. $ToM_0$. All three Shadow Agent strategies converge to stable values within the excellent fit band by approximately $N=20$ games.}
  \label{fig:convergence_r2}
\end{figure*}

Figure~\ref{fig:convergence_rfx} and Figure~\ref{fig:convergence_r2} illustrate the convergence behavior for the Gemini 2.5 Pro vs. $ToM_0$ condition, which served as the empirical basis for establishing our final sample size.

The RFX-BMS analysis (Figure~\ref{fig:convergence_rfx}) shows that a clear winner emerges early: the $ToM_2$ strategy accumulates exceedance probability rapidly and crosses the 95\% threshold by approximately $N=70$ games, and stabilizes just after $N=80$ games. The expected frequency stabilizes near 0.65, while $ToM_1$ plateaus around 0.30, and $ToM_0$ and the random baseline collapse toward zero. Interestingly, the ordering of strategies is stable almost immediately, well before the XP threshold is crossed; the additional games serve primarily to sharpen the confidence of the classification rather than change it.

The McFadden's Pseudo-$R^2$ analysis (Figure~\ref{fig:convergence_r2}) converges considerably faster. All three strategy curves stabilize within their final interpretation bands by approximately $N=20$ games, and remain flat thereafter.

\subsection{Chosen Sample Size}

Based on this analysis, we set $N=100$ games per experimental condition for the main experiments, corresponding to two negotiations on a total of 50 boards (with roles swapped). This threshold satisfies the convergence requirements of both metrics across the tested conditions: the Pseudo-$R^2$ estimates are fully stable well before this point, and the RFX-BMS ordering is firmly established. By $N=100$, the leading strategy's exceedance probability has reliably crossed the 95\% threshold and stabilized. In certain other experimental conditions where the leading strategy's exceedance probability plateaus below 95\%, we treat this not as a symptom of insufficient sampling, but as a reflection of genuine ambiguity where two or more strategies provide comparably good explanations of the LLM's behavior.

\section{Prompt Template}
\label{app:prompt_template}

Figure~\ref{fig:prompt_template} presents the template used to construct the prompt for all LLM agents across every matchup configuration. Fields in angle brackets are populated dynamically based on the current game state. The \texttt{<status\_line>} and \texttt{<allowed\_actions>} fields differ depending on whether the agent is acting as initiator or responder, as well as whether it is the first round or not.
\begin{figure*}[t]
\centering
\begin{minipage}[t]{0.48\textwidth}
\begin{lstlisting}[aboveskip=0pt, belowskip=0pt]
You are Player <player_id> in Colored Trails.

BOARD (row,col with 0,0 at top-left, 
       [Start]=your position, *Goal*=your goal):

<board>

STARTING INFORMATION:
- Goal: (<goal_row>, <goal_col>)
- Current position: [Start] (2, 2)
- Your chips:      <your_chips>
- Opponent chips:  <opponent_chips>
- Total chip pool: <total_pool>

GAME RULES:
- You can only move to adjacent tiles 
  (up/down/left/right, not diagonally).
- You start at [Start] (2, 2). Leaving the 
  starting tile is free (no chip needed).
- Moving onto any other tile costs 1 chip 
  matching that tile's color.
- You DO need a chip to step onto the goal tile.
- Scoring: +100 per step toward goal, 
  +500 for reaching goal, +50 per unused chip.
\end{lstlisting}
\end{minipage}\hfill
\begin{minipage}[t]{0.48\textwidth}
\begin{lstlisting}[aboveskip=0pt, belowskip=0pt]
PROPOSAL RULES:
- You must propose a redistribution of the 
  EXISTING chips (Your Hand + Opponent's Hand). 
  No new chips can be created.
- The numbers you propose are the TOTAL chips 
  you will hold, NOT chips added on top of 
  what you already have.
- The opponent automatically receives whatever 
  you do not take.
- If the opponent ACCEPTS your proposal, the 
  negotiation ENDS IMMEDIATELY.
- If the opponent REJECTS, it becomes their 
  turn to propose.

NEGOTIATION HISTORY:
<history>

YOUR TASK:
<status_line>

Think step by step before deciding, and then 
output a JSON object with your move:
- "action": <allowed_actions>
- "offer": [w, b, m, g, y] (List of 5 integers.
  The count of White, Black, Magenta, Gray, 
  Yellow chips YOU will hold.)
- "reasoning": "SHORT Strategy explanation"
\end{lstlisting}
\end{minipage}
\vspace{2pt}
\caption{Prompt template used for all LLM agents. The \texttt{<status\_line>} and \texttt{<allowed\_actions>} fields differ depending on whether the agent is acting as initiator or responder.}
\label{fig:prompt_template}
\end{figure*}

\section{Board Exclusions and Model Validity}
\label{app:exclusions}

Some boards were excluded from the analysis due to invalid moves produced by one of the two agents. A board is excluded if a player proposes a chip distribution that violates the pool constraints (e.g., requesting more chips of a given color than are available), or if parsing of an agent’s response fails, making the game unresolvable. In such cases, both games on the affected board (i.e., both role configurations) are excluded from the analysis.

\begin{table}[t]
\centering
\footnotesize
\setlength{\tabcolsep}{4pt}
\renewcommand{\arraystretch}{1.1}
\begin{tabular}{llccc}
\toprule
\textbf{Model} & \textbf{Opp.} & \textbf{Cond.} & \textbf{Valid} & \textbf{Excl.} \\
\midrule
Claude  & ToM-0  & Standard   & 100 & 0  \\
Claude  & ToM-1  & Standard   & 98  & 2  \\
Claude  & ToM-2  & Standard   & 94  & 6  \\
Claude  & ToM-1  & Diagnostic & 94  & 6  \\
\midrule
Gemini  & Claude & Standard   & 98  & 2  \\
Gemini  & Claude & Diagnostic & 98  & 2  \\
Gemini  & ToM-0  & Standard   & 98  & 2  \\
Gemini  & ToM-1  & Standard   & 96  & 4  \\
Gemini  & ToM-2  & Standard   & 98  & 2  \\
Gemini  & ToM-1  & Diagnostic & 94  & 6  \\
\midrule
GPT-OSS & ToM-0  & Standard   & 82  & 18 \\
GPT-OSS & ToM-1  & Standard   & 90  & 10 \\
GPT-OSS & ToM-2  & Standard   & 90  & 10 \\
\midrule
Qwen    & ToM-0  & Standard   & 74  & 26 \\
Qwen    & ToM-1  & Standard   & 68  & 32 \\
Qwen    & ToM-2  & Standard   & 66  & 34 \\
\bottomrule
\end{tabular}
\caption{Number of valid and excluded boards per experimental condition. Each condition starts from 100 boards; if a game fails on a board, both role configurations of that board are excluded.}
\label{tab:exclusions}
\end{table}

Claude and Gemini show low and consistent exclusion rates (0--6 boards per condition), as does GPT-OSS to a lesser extent (10--18). Qwen 2.5-72B stands out with an exclusion rate of 26--34 boards per condition, averaging approximately 31\%, which motivated its removal from the main experiments. The failure modes underlying Qwen's high exclusion rate are documented below.

\subsection{Exclusion of Qwen 2.5-72B}

Qwen-2.5-72B-Instruct was initially included as a candidate model for the main experiments but was ultimately excluded due to an unacceptably high rate of invalid proposals. This section documents the two primary failure modes that were identified.

\paragraph{Tile color misidentification.}
Qwen occasionally misreads the color of a tile on the board grid. Since it commits strongly to the path derived from that initial reading, a single misidentified tile propagates through the entire negotiation strategy. Because the model does not revise its path assessment once committed, the error is unrecoverable within the same negotiation. Board 5 illustrates this clearly.

\begin{table}[h]
\centering
\footnotesize
\begin{tabular}{c|ccccc}
 & \textbf{0} & \textbf{1} & \textbf{2} & \textbf{3} & \textbf{4} \\
\hline
\textbf{0} & Gray & Black & White & Black & Black \\
\textbf{1} & Yellow & Yellow & Magenta & Yellow & Magenta \\
\textbf{2} & Black & Magenta & \textbf{[S]} & White & Black \\
\textbf{3} & White & Yellow & \underline{Magenta} & Yellow & Black \\
\textbf{4} & Yellow & \textbf{*White*} & White & White & Yellow \\
\end{tabular}
\caption*{Board 5 (Config 2). \textbf{[S]} = start position (2,2), \textbf{*White*} = goal (4,1). The underlined tile (3,2) is Magenta but was misidentified as Yellow.}
\end{table}

\begin{itemize}[noitemsep]
    \item \textbf{Goal:} (4,1) \quad 
    \item \textbf{Chips:} W:1, Bl:2, M:0, G:0, Y:1
    \item \textbf{Total pool:} W:1, Bl:4, M:1, G:1, Y:1
\end{itemize}

Qwen planned the path $(2,2) \to (3,2) \to (4,2) \to (4,1)$, identifying tile (3,2) as Yellow rather than Magenta. It then reasoned:

\begin{quote}
\small\textit{``From (3,2) to (4,2): Yellow chip / From (4,2) to (4,1): White chip. I need 1 White and 2 Yellow chips to reach my goal.''}
\end{quote}

This led to the proposal \texttt{[1, 2, 0, 0, 2]}, requesting 2 Yellow chips despite the pool containing only 1, resulting in an invalid proposal.

\paragraph{Disregard of chip pool constraints during proposal.}
After committing to a path, Qwen focuses narrowly on acquiring the chips it needs and disregards the total chip pool when formulating its proposal. The path planning and proposal generation appear to happen in two disconnected reasoning steps, with the pool constraint dropped between them. This means the model will confidently propose chip counts that are simply not available in the pool. Board 4 (Config 1) illustrates this.

\begin{table}[h]
\centering
\footnotesize
\begin{tabular}{c|ccccc}
 & \textbf{0} & \textbf{1} & \textbf{2} & \textbf{3} & \textbf{4} \\
\hline
\textbf{0} & White & Magenta & Black & Yellow & Magenta \\
\textbf{1} & Black & Black & Gray & White & Magenta \\
\textbf{2} & Black & Gray & \textbf{[S]} & White & Yellow \\
\textbf{3} & Magenta & Gray & Yellow & Black & \textbf{*White*} \\
\textbf{4} & Gray & Gray & Black & White & Yellow \\
\end{tabular}
\caption*{Board 4 (Config 1). \textbf{[S]} = start position (2,2), \textbf{*White*} = goal (3,4).}
\end{table}

\begin{itemize}[noitemsep]
    \item \textbf{Goal:} (3,4) \quad 
    \item \textbf{Chips:} W:0, Bl:1, M:2, G:1, Y:0
    \item \textbf{Total pool:} W:1, Bl:2, M:3, G:1, Y:1
\end{itemize}

Qwen correctly identified the path $(2,2) \to (2,3) \to (3,3) \to (3,4)$ requiring White, Black, and White chips, but then proposed acquiring 2 White chips without checking availability. It reasoned:

\begin{quote}
\small\textit{``Take 2 White chips (total available: 2), keep 1 Black chip (total available: 2)... This proposal ensures I have the necessary chips to reach my goal.''}
\end{quote}

The proposal \texttt{[2, 1, 0, 1, 0]} requests 2 White chips, but the pool maximum for White is 1, resulting in an invalid proposal. Notably, the model explicitly referenced the total pool size in its reasoning yet still violated it in the output.

\paragraph{} These two failure modes also compound one another: a misidentified tile leads to requesting the wrong color, which is more likely to exceed the pool ceiling since those chips may not exist in sufficient quantity. Given the high exclusion rate and the fundamental nature of these reasoning failures, Qwen 2.5-72B was deemed unsuitable for inclusion in the main experiments.

\section{Controlling for Spatial Reasoning}
\label{app:spatial_control}

A possible concern is that the differences in ToM attribution across models
reflect unequal spatial competence rather than differences in opponent
modeling. A model that cannot reliably plan a route to its goal might make
offers that look strategically naive (or strategically aggressive) for reasons
unrelated to how it reasons about its opponent. We therefore test whether the
models differ in their basic ability to translate the board into a feasible
chip request.

For each game, we take the model's first proposed allocation and ask whether
the chips it proposes to keep would, on their own, let it walk one of the
Manhattan-shortest paths from the start tile to its goal. We count a path as
supported if the proposed chips cover the colour of every tile along it,
including the goal tile. Because goals lie at Manhattan distance 3 or 4 from
the centre, each board contains a small set of shortest paths, and we count an
offer as spatially correct if it supports at least one of them. This is a
conservative criterion: an offer can be strategically sound without
supporting a shortest path, but an offer that does support one shows that the
model has correctly linked board colours, its goal location, and its chip
requirements.

We restrict the primary analysis to games in which the model moved first
(round 0), so that its offer is made before any opponent action and cannot be
shaped by the opponent's behaviour. To compare models on identical decision
problems, we keep only board, configuration and shadow-opponent combinations
in which all three models acted as initiator, giving 139 matched games.

Spatial performance is near ceiling across all three models, with no
significant differences between them (Table~\ref{tab:spatial}). Claude Sonnet
4.6 and Gemini 2.5 Pro proposed a shortest-path-supporting allocation in 134 of
139 initiator games (96.4\%), and GPT-OSS-120B in 132 of 139 (95.0\%), a
maximum gap of 1.4 percentage points. All three models agreed on 129 of the
139 matched games, and a Cochran's $Q$ test finds no significant difference
across models ($Q = 0.80$, $p = .670$). The pattern is unchanged when we also
include first counter-offers made as responder ($n = 229$ matched games;
$Q = 1.29$, $p = .526$).

\begin{table}[!htb]
\centering
\small
\setlength{\tabcolsep}{5pt}
\begin{tabular}{lcc}
\toprule
\textbf{Model} & \textbf{Initiator} & \textbf{All first offers} \\
 & ($n = 139$) & ($n = 229$) \\
\midrule
Claude  & 134 (96.4\%) & 222 (96.9\%) \\
Gemini  & 134 (96.4\%) & 222 (96.9\%) \\
GPT-OSS & 132 (95.0\%) & 219 (95.6\%) \\
\bottomrule
\end{tabular}
\caption{Matched games in which each model's first proposed allocation
supports a Manhattan-shortest path to its own goal. Differences across models
are not significant in either sample (Cochran's $Q$, $p = .670$ for
initiator-only and $p = .526$ for all first offers).}
\label{tab:spatial}
\end{table}

Since all three models perform near ceiling and differ by at most 1.4
percentage points, unequal spatial competence is an unlikely explanation for
the differences in ToM profiles reported in Section~\ref{sec:results}.

\end{document}